\documentclass[letterpaper]{article}
\usepackage{aaai2027}
\usepackage[hyphens]{url}
\usepackage{graphicx}
\usepackage{natbib}
\usepackage{caption}
\usepackage{booktabs}
\usepackage{tabularx}
\usepackage{amsmath}
\usepackage{amssymb}
\usepackage{amsfonts}
\usepackage{amsthm}
\usepackage{xcolor}
\usepackage{listings}
\usepackage{placeins}
\usepackage{algorithm}
\usepackage{algpseudocode}

\newcommand{\std}[1]{\textsubscript{\textcolor{black!50}{$\pm$#1}}}
\newcolumntype{Y}{>{\centering\arraybackslash}X}

\newtheorem{proposition}{Proposition}

\title{Lossless but Meaningless: A Diagnostic for Latent Communication in Multi-Agent LLMs}

\author{
    Qinglin Zeng\textsuperscript{1},
    Jusheng Zhang\textsuperscript{1},
    Luozhang Xu\textsuperscript{1},
    Jiangqi Huang\textsuperscript{2},\\
    Ningyuan Liu\textsuperscript{1},
    Jin Jiang\textsuperscript{3},
    Wenhao Wang\textsuperscript{4,*},
    Keze Wang\textsuperscript{1,*}
}

\affiliations{
    \textsuperscript{1}School of Computer Science and Engineering,
    Sun Yat-sen University\\
    \textsuperscript{2}School of Artificial Intelligence,
    Sun Yat-sen University\\
    \textsuperscript{3}College of Computing and Artificial Intelligence,
    United Arab Emirates University\\
    \textsuperscript{4}Vast Intelligence Lab
}

\makeatletter
\let\artiface@maketitle\@maketitle
\def\@maketitle{%
  \artiface@maketitle
  \begin{center}
    \centering
    \small
    \includegraphics[width=1\textwidth]{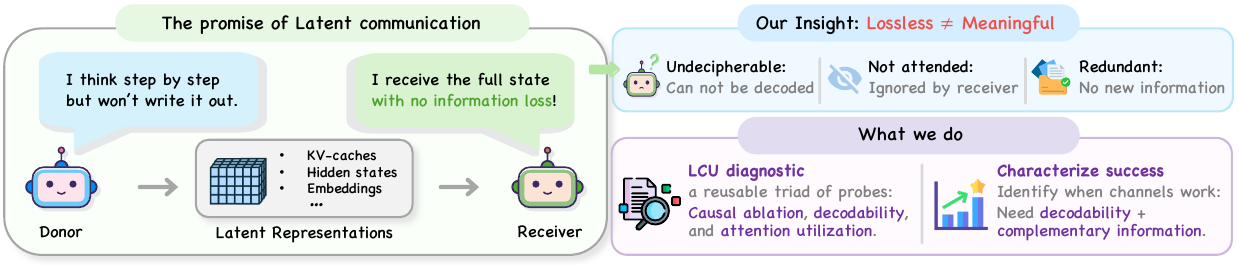}
    \captionof{figure}{\textbf{Lossless is not usable.} A latent hand-off can preserve everything the donor encodes and still be undecipherable, ignored, or redundant to the receiver: all information, no usable meaning. Our LCU probes (causal ablation, decodability, attention) tell the two apart.}
    \label{Fig: teasor}
     \vspace{-0mm}
  \end{center}
}
\makeatother

\begin{document}
\maketitle

\begin{abstract}
A growing line of work lets large language model (LLM) agents communicate through \emph{latent} signals such as KV-caches, hidden states, embeddings, or fused caches, rather than text, reporting large speedups and accuracy gains over text-based multi-agent systems (MAS) and single agents. The case rests on a ``lossless'' intuition: passing continuous state preserves information that text serialization discards, so it should escape the information bottleneck of language. We ask whether, under matched configurations, latent communication actually buys accuracy. We answer with a reusable diagnostic, \textbf{Latent Channel Utility (LCU)}, which reads three probes (causal ablation, decodability, and attention utilization) through a $\mathcal{V}$-usable-information lens, together with a short principle that makes the intuition precise: Shannon-losslessness does not imply usable information. Across four channel types, two model families, and seven tasks, LCU reveals two regimes. \emph{Training-free} channels are \emph{inert}: ablating or shuffling them leaves accuracy unchanged, their contents decode to question-independent placeholders, and the receiver barely attends to them, so latent collaboration reduces to an expensive single agent. The only channel that carries decodable information is a \emph{trained} one, and even it is fragile: within a single model pair its effect flips sign across tasks, it never beats simply using the stronger model, and its apparent gains vanish once the baseline is allowed a chain of thought. A single predictive law explains both regimes: latent communication helps only when the channel is trained to be decodable in the receiver's space and the donor supplies the information the receiver lacks. Lossless transmission of activations is not transmission of meaning. \noindent Code is available at \url{https://github.com/zqinglin/latent-audit}.
\end{abstract}

\section{Introduction}
Recent multi-agent LLM systems replace text messages between agents with \emph{latent} communication: passing KV-caches, last-layer hidden states, embeddings, or neurally fused caches directly between models~\citep{zou2025latentmas,tang2025sde,pham2024cipher,fu2025c2c}. The appeal is twofold. First, latent exchange avoids the token-by-token cost of natural language. Second, and more fundamentally, latent state is argued to be ``lossless'' relative to text serialization: a hidden state carries more than the discrete token it would be decoded into, so routing it directly should preserve information that language throws away~\citep{zheng2025thoughtcomm,du2026interlat}. Under this view latent communication \emph{escapes the information bottleneck} of text, and the reported results are striking: double-digit accuracy improvements over text-based MAS and single agents, at a fraction of the compute~\citep{ramesh2025activations,jin2026agentprimitives}.

Efficiency is not in dispute: skipping text generation is genuinely cheaper. What we scrutinize is the \emph{accuracy} claim, and we do so under two conditions that headline comparisons often omit: \emph{matched compute} and a \emph{properly configured single-agent baseline} (one that, like the multi-agent systems it is compared against, is allowed to produce a chain of thought~\citep{wei2022cot}). The question is whether, holding these fixed, routing collaboration through a latent channel delivers accuracy a strong single model cannot. Our answer is largely negative; more usefully, we explain \emph{why} the channel fails and characterize \emph{when} it can succeed.

The reason, we argue, is a confusion between two senses of ``information.'' Losslessness is a statement about mutual information: the latent signal retains what the donor encoded. But what helps a receiver is \emph{usable} information: structure the receiver can actually decode and act on. A latent message can be perfectly lossless and yet, to an untrained receiver, be an undeciphered script, a Rosetta Stone with no key. We make this precise with a $\mathcal{V}$-usable-information principle and operationalize it with LCU, a three-probe diagnostic that asks, for any latent channel, whether the receiver's behavior actually depends on what the channel carries.

\noindent\textbf{Contributions.}
\begin{itemize}
\item \textbf{A principle and a diagnostic.} We show that Shannon-losslessness does not imply positive $\mathcal{V}$-usable information (Prop.~\ref{prop:usable}), and turn it into \textbf{Latent Channel Utility (LCU)}: a reusable triad of probes (causal ablation, decodability, and attention utilization) that estimates whether a latent channel transmits usable task information.
\item \textbf{An equal-configuration re-evaluation.} Across two model families, seven tasks, and four channel types, training-free latent MAS matches a properly configured single agent, while its reported gains track an under-configured baseline; text-MAS yields real but modest gains over a $1\times$ single agent that an equal-compute single agent matches or surpasses, so neither channel offers a reliable advantage once compute is equalized.
\item \textbf{A mechanism: inertness.} For training-free channels (KV, state-delta, and embedding substrates), LCU shows the channel is ignored at the attention level and carries question-independent placeholder content. We recast the ``lossless / avoids error propagation'' property as inertness.
\item \textbf{A predictive law, validated.} Faithfully reproducing a trained cache-fusion method, we show its gains are fragile: they sign-flip across tasks within one model pair and never exceed the stronger constituent, and LCU's per-pair verdicts match the per-pair outcomes, confirming the law's predictions.
\end{itemize}

\noindent\textbf{Roadmap.} We proceed by three questions. \emph{Are the reported gains real?} Under matched configuration and equal compute, training-free latent communication does not beat a properly-configured single agent (Section~\ref{sec:real}). \emph{Why not?} Three probes give one answer: the channel is \textbf{inert}. Removing it changes nothing, its contents do not depend on the question, and the receiver barely attends to it (Section~\ref{sec:why}). \emph{When can a latent channel help?} Only a \textbf{trained} channel that is decodable in the receiver's space and supplies information it lacks, and even then the gain is \textbf{fragile} (Section~\ref{sec:when}). One principle runs underneath all three: losslessness is not usable information.


\section{Related Work}

\textbf{Text-based MAS and the equal-compute critique.}
Text-based MAS commonly coordinate through natural-language debate, which has reported gains in factuality and reasoning~\citep{du2024debate}. Subsequent systems extend this paradigm through multi-round discussion and confidence-weighted consensus~\citep{chen2024reconcile}, while sampling-and-voting ensembles show that accuracy can also improve simply by instantiating more agents~\citep{li2024moreagents}. These results make it important to distinguish gains due to communication from those due to additional sampling and inference. A recent line argues that single agents under matched thinking budgets rival multi-agent text systems~\citep{tran2026singleagent}, framing multi-agent gains as a compute artifact via a data-processing-inequality (DPI) argument. That work targets \emph{text} collaboration and multi-hop reasoning; our study is orthogonal and complementary: we target the \emph{latent}-specific ``lossless'' claim, supply a causal mechanism, and separate training-free from trained channels.

\textbf{Latent multi-agent communication.}
Rather than serialize to text, these methods share continuous state: KV-cache / last-layer hidden-state handoff~\citep{zou2025latentmas}, state-delta exchange~\citep{tang2025sde}, embedding-level debate~\citep{pham2024cipher}, and trained KV-cache fusion~\citep{fu2025c2c}. Closely related activation communication methods combine intermediate activations from different agents directly inside the receiver's forward pass, avoiding additional decoding and training~\citep{ramesh2025activations}. Our empirical audit focuses on the four released systems above, which span KV-cache, state-delta, embedding, and trained cache-fusion substrates. All report accuracy gains over text MAS
or single agents. We reproduce each under its released configuration and then re-evaluate under matched configurations, asking not only \emph{whether} but \emph{why} the channel helps.

\textbf{Usable information and probing.}
We ground decodability in $\mathcal{V}$-usable
information~\citep{xu2020usable}, which measures the information a bounded predictive family can extract. This bounded-family view is important because probing conclusions depend on the capacity and controls of the chosen decoder~\citep{hewitt2019probes}. We connect our representational probe to prior work that projects intermediate states into vocabulary space through the model's unembedding~\citep{geva2022vocabulary}. Learned layer-wise
translators such as the Tuned Lens can produce more reliable vocabulary readouts than direct unembedding, demonstrating that apparent decodability is probe dependent~\citep{belrose2023tunedlens}. We therefore treat
unembedding as a fixed representational diagnostic rather than conclusive evidence of information absence. Because attention weights alone need not provide a faithful causal explanation~\citep{jain2019attention,wiegreffe2019attention},
we use attention only as a complementary utilization probe alongside causal ablation. To our knowledge we are the first to use this lens to audit inter-agent latent channels.

\section{Setup, the LCU Diagnostic, and a Usable-Information Principle}

\subsection{Protocol}
We follow a strict order. We (i) reproduce each method's headline numbers under its \emph{released} configuration before any comparison; (ii) compare against the released-code \emph{default} single-agent baseline, which enables chain-of-thought, rather than a stripped baseline; and (iii) equalize compute. Our substrates span the taxonomy of latent channels: a training-free KV-handoff method (\textsc{LatentMAS}~\citep{zou2025latentmas}), a training-free state-delta channel (\textsc{SDE}~\citep{tang2025sde}), a training-free embedding-debate method (\textsc{Cipher}~\citep{pham2024cipher}, reproduced on Llama-2-7B~\citep{touvron2023llama2}), and a trained cache-fusion method (\textsc{C2C}~\citep{fu2025c2c}, using the official weights). Models are Qwen3 (4B/14B)~\citep{yang2025qwen3} and DeepSeek-R1-Distill-Llama-8B~\citep{guo2025deepseek}; tasks are GSM8K~\citep{cobbe2021gsm8k}, GPQA~\citep{rein2023gpqa}, MBPP+~\citep{austin2021mbpp,liu2023evalplus}and HumanEval+~\citep{liu2023evalplus}, AIME-24~\citep{2024aime}, ARC-C~\citep{clark2018arc}, MedQA~\citep{jin2020medqa}, and MMLU-Redux~\citep{gema2025mmlu}.

\subsection{Latent Channel Utility}
For a latent channel from a donor to a receiver, LCU runs three probes (Algorithm~\ref{alg:lcu}).
\textbf{(1) Causal ablation} measures $\Delta=\mathrm{acc}_{\text{on}}-\mathrm{acc}_{\text{off}}$, where the ``off'' condition removes or replaces the channel. $\Delta\approx0$ means the receiver's output does not depend on what the channel carries.
\textbf{(2) Decodability} asks what the channel contains: we map its contents into vocabulary space through the model's output embedding, read off the nearest tokens, and measure how much those contents vary across questions (cross-question cosine similarity). Contents nearly constant across different questions cannot carry question-specific information.
\textbf{(3) Utilization} measures the share of the receiver's attention that lands on the channel positions, relative to a uniform share. We read the three probes as complementary estimates of the \emph{receiver-decodable} information in the channel.

\begin{figure*}[!t]
  \centering
  \includegraphics[width=1\textwidth]{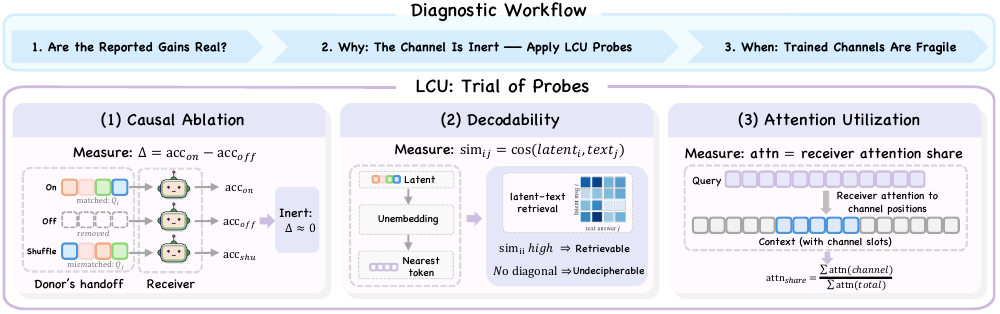}
  \vspace{-3mm}
  \caption{\textbf{The LCU diagnostic.} Latent Channel Utility (LCU) audits a latent agent-to-agent channel with three probes, each an empirical estimator of the receiver's $\mathcal{V}$-usable information $I_{\mathcal{V}}$. \emph{Top (workflow):} under matched configuration (two model families, seven tasks) we run the channel, apply the probes, aggregate them into a usable-information estimate, and issue a diagnostic verdict summarizing the channel's observed contribution to the receiver's task performance. \emph{Bottom (probes):} \textbf{(1) Causal ablation}: the accuracy change when the hand-off is removed or shuffled ($\Delta=\mathrm{acc}_{\text{on}}-\mathrm{acc}_{\text{off}}$; $\Delta\!\approx\!0$ means inert). \textbf{(2) Decodability}: project each latent message through the unembedding and try to retrieve its own answer text ($\mathrm{sim}_{ij}\!=\!\cos(\mathrm{latent}_i,\mathrm{text}_j)$; no diagonal means the contents are question-independent and undecipherable). \textbf{(3) Attention utilization}: the receiver's attention mass on the channel positions as a share of the total. A channel is \emph{useful} only if it is decodable in the receiver's space and supplies information the receiver lacks.}
  \label{Fig: pipeline}
  \vspace{-2mm}
\end{figure*}

\textbf{Implementation.} The handoff is the donor's KV-cache built up over its latent forward steps (default $S{=}10$): at each step the donor feeds its previous last-layer hidden state back in as the next input, without decoding it to a token, and the resulting keys and values are spliced into the receiver's context. For \emph{causal ablation}, the ``off'' condition runs the receiver with this handoff removed from its context, and the \emph{shuffle} control replaces a question's handoff with another question's. For \emph{decodability}, we project each latent hidden state through the output embedding to its nearest token, and summarize question-dependence as the mean off-diagonal cosine among the $\ell_2$-normalized first-step handoff vectors across questions. For \emph{utilization}, we sum the receiver's attention over the $S$ handoff key-positions, divide by its total attention mass, and compare this against the uniform share $S/L$ for a context of length $L$, as well as against position-matched text and noise fillers (Table~\ref{tab:attn}). The decodability and attention probes are reported at $S{=}8$; the main pipeline uses $S{=}10$, and the readings are unchanged at $S\in\{20,40\}$ (Table~\ref{tab:decode}).

\begin{algorithm}[t]
\caption{Latent Channel Utility (LCU)}
\label{alg:lcu}
\small
\begin{algorithmic}[1]
\Require donor $D$, receiver $R$; eval set $\{(q_i,a_i)\}_{i=1}^{n}$; channel slots $P$ in a length-$L$ context; tolerances $\varepsilon,\tau$
\Ensure scores $(\Delta,\mathrm{sim},\mathrm{attn})$ and a channel verdict
\State $Z_i \gets D(q_i)$ \textbf{for }$i=1,\dots,n$ \Comment{donor's latent message}
\Statex \emph{Probe 1 (causal ablation): accuracy contribution}
\State $\mathrm{acc}_{\mathrm{on}} \gets \tfrac1n\sum_i \mathbb{1}[R(q_i,Z_i)=a_i]$
\State $\mathrm{acc}_{\mathrm{off}} \gets \tfrac1n\sum_i \mathbb{1}[R(q_i,\varnothing)=a_i]$ \Comment{channel removed}
\State $\Delta \gets \mathrm{acc}_{\mathrm{on}}-\mathrm{acc}_{\mathrm{off}}$ \Comment{shuffle ctrl: $Z_i\!\gets\!Z_{j\ne i}$}
\Statex \emph{Probe 2 (decodability): do the contents depend on $q$?}
\State $\mathrm{sim} \gets \operatorname{mean}_{i\ne j}\cos(Z_i,Z_j)$ \Comment{readout $=\arg\max\operatorname{unembed}(Z_i)$}
\Statex \emph{Probe 3 (utilization): does $R$ attend to $Z$?}
\State $\mathrm{attn} \gets \big(\textstyle\sum_{p\in P}\alpha_R(p)\big)\big/\big(\textstyle\sum_p\alpha_R(p)\big)$ \Comment{uniform $=|P|/L$}
\Statex \emph{Verdict:}
\If{$|\Delta|\le\varepsilon$ \textbf{and} $\mathrm{sim}\ge\tau$ \textbf{and} $\mathrm{attn}\le |P|/L$}
  \State \Return \textsc{inert}
\ElsIf{$|\Delta|>\varepsilon$ \textbf{and} $\operatorname{sign}(\Delta)$ flips across tasks/scales}
  \State \Return \textsc{fragile}
\Else
  \State \Return \textsc{useful} if $\Delta>\varepsilon$;
  \textsc{harmful} if $\Delta<-\varepsilon$;
  \textsc{inconclusive} otherwise
\EndIf
\end{algorithmic}
\end{algorithm}

\subsection{A Usable-Information Principle}
The probes share one referent: \emph{$\mathcal{V}$-usable information}~\citep{xu2020usable}, the part of what a latent $Z$ carries about a target $A$ that the receiver's own bounded computations $\mathcal{V}$ can actually extract,
\begin{equation}
\label{eq:vinfo}
I_{\mathcal{V}}(Z\!\to\!A)=H_{\mathcal{V}}(A)-H_{\mathcal{V}}(A\mid Z),
\end{equation}
where $H_{\mathcal{V}}(A\mid Z)$ is the smallest expected log-loss any predictor $g\in\mathcal{V}$ attains from $Z$, and $H_{\mathcal{V}}(A)$ the same from a null input~\citep{xu2020usable}.

Equation~\eqref{eq:vinfo} separates two quantities the ``lossless'' argument conflates. Shannon information $I(Z;A)$ says the answer \emph{exists} inside $Z$; $I_{\mathcal{V}}$ says a decoder in $\mathcal{V}$ can \emph{surface} it. Losslessness controls the first and upper-bounds the second, but never lower-bounds it: if no $g\in\mathcal{V}$ reads $Z$, then $H_{\mathcal{V}}(A\mid Z)=H_{\mathcal{V}}(A)$ and $I_{\mathcal{V}}=0$ however large $I(Z;A)$ is. A channel can thus be perfectly lossless yet useless to an untrained receiver.

This gap is not hypothetical; the simplest channel already realizes it.
\begin{proposition}[Lossless $\nRightarrow$ usable]
\label{prop:usable}
There exist a target $A$, a latent message $Z$, and a bounded predictor family $\mathcal{V}$ for which the channel is Shannon-lossless yet carries no usable information: $I(Z;A)=H(A)$ while $I_{\mathcal{V}}(Z\!\to\!A)=0$.
\end{proposition}
\begin{proof}
Let $A$ be uniform on a finite set and encode it losslessly as $Z$, so that $Z$ determines $A$ and $I(Z;A)=H(A)$. 

Next, place the answer where $\mathcal{V}$ cannot read it: let it occupy a coordinate of $Z$ on which no $g\in\mathcal{V}$ depends, or, equivalently, encrypt it under a key absent from $\mathcal{V}$. 

Every $g\in\mathcal{V}$ is then independent of $A$ given $Z$, so its expected log-loss from $Z$ equals its loss from a null input. Hence $H_{\mathcal{V}}(A\mid Z)=H_{\mathcal{V}}(A)$, which yields $I_{\mathcal{V}}(Z\!\to\!A)=0$.
\end{proof}
\noindent The latent hand-off is precisely this situation: an undeciphered code that the receiver holds but cannot invert, a Rosetta Stone with no key. Whether real handoffs are inert or merely undeciphered is then an empirical question, and the three probes are how we answer it.

\noindent\textbf{A predictive law.} It follows that a latent channel raises accuracy only when two conditions hold. First, a decoder for it must lie in the receiver's family $\mathcal{V}$; training-free transfer does not supply one, though end-to-end training can install it. Second, the donor must carry task information the receiver lacks. Training-free channels meet neither condition and are \emph{inert}; a trained channel meets the first, but the second is task- and scale-dependent, so it is \emph{fragile}. The three probes estimate $I_{\mathcal{V}}$ from three sides: $\Delta$ is its causal footprint, decodability its representational footprint, and utilization its attentional footprint.

\section{Are the Reported Gains Real?}
\label{sec:real}
\begin{figure*}[t]\centering
\includegraphics[width=\textwidth]{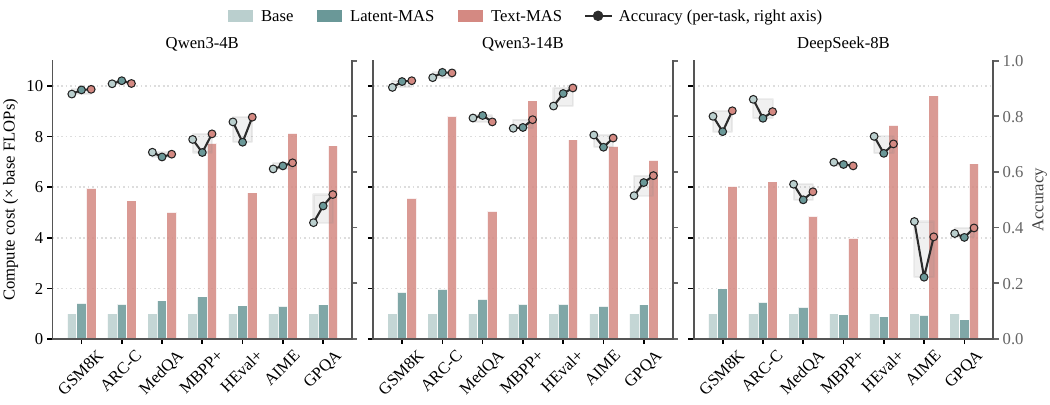}
\vspace{-5mm}
\caption{\textbf{Latent-MAS is an expensive single agent.} Per-benchmark compute cost normalized to the single agent (bars, left axis) and per-task accuracy of all three methods (markers and connecting line, right axis), across seven benchmarks and three models. Latent-MAS costs $1.3$--$2.0\times$ the base FLOPs at essentially unchanged accuracy, a Pareto-dominated operating point, while Text-MAS pays $5$--$10\times$ for at most moderate gains. Within each benchmark the accuracy markers stay flat: extra test-time compute, not the channel, is what moves accuracy.}
\label{fig:eff}
\end{figure*}
Table~\ref{tab:main} reports base/text/latent accuracy under matched configuration. Across tasks and scales, training-free latent MAS matches the single-agent baseline on the Qwen backbones ($\mathrm{latent}\approx\mathrm{base}$); on the transferred DeepSeek backbone it falls below base (Appendix~\ref{app:collapse}). Text-MAS yields only \emph{moderate} gains, and only on part of the hard tasks (GPQA $+0.07$ and HumanEval+ $+0.07$ at 14B); on AIME a properly-configured single agent already matches text-MAS ($0.733$ vs.\ $0.722$), and MedQA is within noise. Where the task is easy enough that a single agent already saturates (GSM8K, ARC-C), no form of collaboration moves the needle; where it is hard, text collaboration helps modestly at best, and latent collaboration does not.

A natural objection is that the text-MAS gains reflect extra compute rather than collaboration itself. We match compute by giving a single agent the same token budget through self-consistency~\citep{wang2023selfconsistency} (maj@$K$; Table~\ref{tab:equalcompute}), and this erases any consistent text-MAS advantage. On AIME the equal-compute single agent overtakes text-MAS, latent-MAS, and the $1\times$ agent at once (maj@4 $0.789$ vs.\ text $0.722$), and it leads again on MedQA, while text-MAS keeps only a narrow edge on GPQA ($0.587$ vs.\ $0.530$). No channel, latent or text, stays ahead of a single agent that spends the same compute, which leaves the channel itself, not a weak baseline or a compute gap, as the object of study.

\begin{table*}[t]\centering\footnotesize
\setlength{\tabcolsep}{4pt}\renewcommand{\arraystretch}{1.1}
\caption{Matched-configuration accuracy (mean$\pm$std over 3 seeds). Training-free latent $\approx$ base on the Qwen backbones. On DeepSeek-R1-Distill, a model outside LatentMAS's released setups that we add to probe cross-model transfer, latent falls below base: the protocol collapses generation to very short outputs (Appendix~\ref{app:collapse}), so the method does not transfer robustly. Text-MAS gives moderate gains on GPQA and HumanEval+ ($\sim$6--7 points) but not on AIME or MedQA, where a properly-configured single agent matches or exceeds it. \textbf{Bold} marks the best of the three per model--task. DeepSeek $=$ DeepSeek-R1-Distill-Llama-8B.}
\label{tab:main}
\begin{tabularx}{\textwidth}{@{}l *{9}{Y}@{}}
\toprule
 & \multicolumn{3}{c}{Qwen3-4B} & \multicolumn{3}{c}{Qwen3-14B} & \multicolumn{3}{c}{DeepSeek-8B}\\
\cmidrule(lr){2-4}\cmidrule(lr){5-7}\cmidrule(lr){8-10}
Task & base & text & latent & base & text & latent & base & text & latent\\
\midrule
GPQA & 0.418\std{.009} & \textbf{0.519}\std{.006} & 0.478\std{.020} & 0.515\std{.007} & \textbf{0.587}\std{.006} & 0.562\std{.013} & 0.379\std{.008} & \textbf{0.399}\std{.018} & 0.365\std{.005}\\
GSM8K & 0.880\std{.002} & \textbf{0.897}\std{.008} & 0.895\std{.002} & 0.904\std{.002} & \textbf{0.928}\std{.004} & 0.925\std{.006} & 0.800\std{.009} & \textbf{0.820}\std{.035} & 0.745\std{.002}\\
MBPP+ & 0.717\std{.008} & \textbf{0.737}\std{.056} & 0.670\std{.011} & 0.757\std{.005} & \textbf{0.788}\std{.029} & 0.760\std{.012} & \textbf{0.635}\std{.009} & 0.622\std{.008} & 0.627\std{.009}\\
AIME24 & 0.611\std{.068} & \textbf{0.678}\std{.042} & 0.622\std{.031} & \textbf{0.733}\std{.000} & 0.722\std{.016} & 0.689\std{.016} & \textbf{0.422}\std{.057} & 0.367\std{.033} & 0.222\std{.016}\\
ARC-C & 0.917\std{.001} & 0.918\std{.008} & \textbf{0.928}\std{.001} & 0.939\std{.003} & 0.956\std{.004} & \textbf{0.958}\std{.002} & \textbf{0.861}\std{.006} & 0.817\std{.006} & 0.793\std{.006}\\
HumanEval+ & 0.780\std{.009} & \textbf{0.797}\std{.086} & 0.707\std{.010} & 0.837\std{.010} & \textbf{0.902}\std{.022} & 0.882\std{.008} & \textbf{0.728}\std{.026} & 0.701\std{.023} & 0.667\std{.015}\\
MedQA & \textbf{0.671}\std{.004} & 0.664\std{.016} & 0.654\std{.011} & 0.794\std{.015} & 0.780\std{.012} & \textbf{0.803}\std{.012} & \textbf{0.556}\std{.022} & 0.529\std{.020} & 0.500\std{.020}\\
\bottomrule
\end{tabularx}
\vspace{-2mm}
\end{table*}

\begin{table}[t]\centering\small
\caption{Equal-compute control (Qwen3-14B): a single agent using self-consistency (maj@$K$, ${\approx}K\times$ the single-agent tokens) vs.\ text-MAS (Table~\ref{tab:main}). Once compute is matched, text-MAS holds no consistent advantage: the single agent surpasses it on AIME (maj@4 $0.789$ vs.\ $0.722$) and MedQA, and trails only narrowly on GPQA. maj@$K$ is mean$\pm$std over 3 seeds (GPQA full 198, AIME-24 full 30, MedQA full 300). Code tasks are omitted: majority vote is undefined for free-form code.}
\label{tab:equalcompute}
\begin{tabularx}{\linewidth}{@{}
  >{\raggedright\arraybackslash}p{1.5cm}
  *{4}{>{\centering\arraybackslash}X}
@{}}
\toprule
Task & maj@1 & maj@2 & maj@4 & text-MAS\\
\midrule
GPQA    & 0.527\std{.013} & 0.505\std{.015} & 0.530\std{.011} & \textbf{0.587}\\
AIME-24 & 0.689\std{.042} & 0.722\std{.042} & \textbf{0.789\std{.016}} & 0.722\\
MedQA   & 0.802\std{.016} & 0.807\std{.003} & \textbf{0.821\std{.010}} & 0.780\\
\bottomrule
\end{tabularx}
\vspace{-4mm}
\end{table}

\section{Why: The Channel Is Inert}
\label{sec:why}
Table~\ref{tab:main} establishes \emph{that} training-free latent collaboration does not help; the three LCU probes explain \emph{why}, each exposing one of the failure modes in Figure~\ref{Fig: teasor}: the channel is \emph{redundant} (removing it changes nothing), \emph{undecipherable} (its contents do not depend on the question), and \emph{unattended} (the receiver barely reads it). The verdict is uniform across the KV, state-delta, and embedding substrates (Table~\ref{tab:ablation}).

\textbf{The receiver's output does not depend on the channel.} We run the receiver with the latent handoff removed, and separately with it replaced by another question's handoff. Accuracy is unchanged in both cases, on GPQA and GSM8K and for both Qwen3-14B and DeepSeek (Table~\ref{tab:ablation}), and it stays unchanged at the larger step counts the method itself uses ($S\in\{20,40\}$), ruling out a degenerate zero-step explanation. The same ablation applied to a \emph{text} handoff drops accuracy sharply ($\Delta=+0.30$ on GPQA), so the probe does register a channel when the receiver actually uses one. The latent channel leaves essentially no causal footprint.

\textbf{The contents do not depend on the question.} Decoded through the unembedding, the latent thoughts read as punctuation- and think-tag placeholders, and their representations are nearly identical from one question to the next (cross-question cosine $\approx0.98$; Table~\ref{tab:decode}), a pattern that holds at $S{=}40$ and on both model families. Contents that barely vary with the question cannot carry question-specific information.
\begin{figure}[t]\centering
\includegraphics[width=\linewidth]{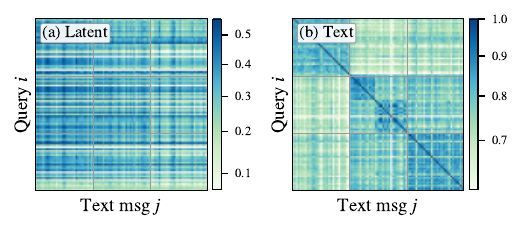}
\vspace{-6mm}
\caption{\textbf{The latent hand-off carries no question-specific content.} Same-question retrieval on Qwen3-14B (90 questions, three domains of 30). Columns are text answers in both panels; rows are latent messages in \textbf{(a)} and text answers in \textbf{(b)}. \textbf{(a)} Latent messages show \emph{no} diagonal (top-1 self-retrieval $0.03$; chance $0.01$): a latent message cannot identify its own question. \textbf{(b)} Text messages retrieve perfectly (top-1 $1.00$) and cluster by domain. This is robust to the representation anisotropy that inflates raw cross-question cosine.}
\label{fig:decode}
\vspace{-3mm}
\end{figure}

\textbf{The receiver does not read the channel.} In a position-matched battery, we place six different fillers in the same handoff slots and score both backbones (Table~\ref{tab:attn}). The latent handoff draws the \emph{lowest} average attention of the six, below real text, shuffled text, random tokens, and norm-matched noise. Its only apparent exception is a slightly higher per-head \emph{maximum} than coherent text, but that is a surprisal effect rather than latent-specific reading: random noise reaches a comparable maximum and random tokens exceed it, while coherent text, the most meaningful filler, draws the least peak attention. No head specifically reads the channel, corroborating the causal null at the attention level.
\begin{figure}[t]\centering
\vspace{-4mm}
\includegraphics[width=\linewidth]{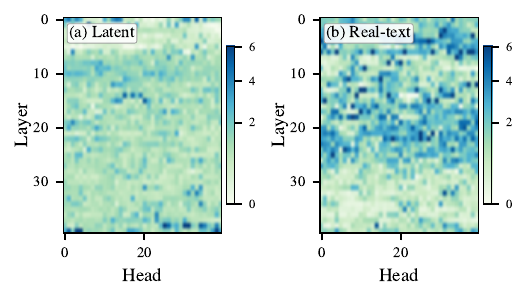}
\vspace{-6mm}
\caption{\textbf{The receiver does not read the latent hand-off.} Per-head attention on the $S{=}8$ hand-off key-positions (Qwen3-14B), under a strict position-matched control where only the slot \emph{content} differs: \textbf{(a)} the latent hand-off vs.\ \textbf{(b)} real text in the same slots. The latent hand-off draws $1.19\%$ of attention on average vs.\ $1.75\%$ for text, both below the uniform share ($3.9\%$).}
\label{fig:attn}
\vspace{-2mm}
\end{figure}

The three probes converge on one mechanism. The handoff is a deterministic function of the donor's input, so it loses nothing in the Shannon sense, yet no decoder in the receiver turns it into a better answer: high mutual information, near-zero usable information (Eq.~\ref{eq:vinfo}). This also reframes a property that has been read as a safety feature. Injecting an error into the donor's plan leaves the receiver's answer unchanged, which looks like the channel being ``immune'' to error propagation; in fact it propagates neither errors nor useful content. What one method presents as avoiding information loss from an unluckily sampled reasoning path~\citep{tang2025sde} is, in this reproduced setting, simply inertness.

\begin{table}[t]\centering\small
\setlength{\tabcolsep}{6pt}\renewcommand{\arraystretch}{1.1}
\caption{\textbf{Causal ablation: does the output depend on the channel?} $\Delta$ = accuracy change when the channel is removed (GPQA/GSM8K, both backbones). Every training-free latent channel is \emph{inert} ($\Delta\approx0$), across the KV, state-delta, and embedding substrates and a heterogeneous-model variant; the real-text channel (positive control) is not ($\Delta=+0.30$), so the probe does register a channel the receiver uses.}
\label{tab:ablation}
\begin{tabularx}{\linewidth}{@{}>{\raggedright\arraybackslash}X r@{}}
\toprule
Channel (substrate) & ablation $\Delta$\\
\midrule
\textsc{LatentMAS} KV (14B)         & $0.00$\\
\textsc{LatentMAS} KV (DeepSeek)    & $0.00$\\
\quad cross-model (heterogeneous)   & $0.01$\\
\textsc{Sde} state-delta            & $\le0.05$ (n.s.)\\
\textsc{Cipher} embedding debate    & $+0.02$\\
\midrule
Real-text channel (control)         & $+0.30$\\
\bottomrule
\end{tabularx}
\vspace{-3mm}
\end{table}

\begin{table}[t]\centering\small
\setlength{\tabcolsep}{6pt}\renewcommand{\arraystretch}{1.1}
\caption{\textbf{Decodability: what is in the message?} sim = cross-question cosine of the unembedding-decoded contents (near $1$ = the message barely varies with the question; readings hold at $S\in\{20,40\}$). The KV handoff decodes to question-independent placeholders; \textsc{Cipher}'s embedding is genuinely content-bearing, yet neither buys accuracy (Table~\ref{tab:ablation}), which is the point. Receiver attention to the KV handoff is analyzed separately in Table~\ref{tab:attn}.}
\label{tab:decode}
\begin{tabularx}{\linewidth}{@{}>{\raggedright\arraybackslash}X >{\centering\arraybackslash}c >{\raggedright\arraybackslash}l@{}}
\toprule
Substrate & decode sim & reading\\
\midrule
KV handoff (14B)          & $0.98$ & question-independent\\
KV handoff (DeepSeek)     & $0.96$ & question-independent\\
\textsc{Cipher} embedding & $0.59$ & content-bearing\\
\bottomrule
\end{tabularx}
\end{table}

\begin{table}[t]\centering\small
\setlength{\tabcolsep}{5pt}
\caption{Position-matched attention control on the KV handoff (median over $N{=}198$ questions; values in \%). Six fillers are placed in the \emph{same} slots and scored by the receiver. \emph{attn} = share of receiver attention on the slots (uniform $\approx3\%$); \emph{max} = the single most-attending head's share. \textbf{Bold} marks each column's decisive entry: the latent handoff draws the \emph{lowest} average attention of the six fillers (attn), yet the \emph{highest} per-head peak (max) belongs to a non-latent filler: norm-matched noise on 4B and random tokens on 14B. Random tokens exceed the latent peak on both models. The peak is therefore a surprisal effect at an unusual input, not latent-specific reading.}
\label{tab:attn}
\begin{tabularx}{\linewidth}{@{}>{\raggedright\arraybackslash}p{3cm} *{4}{>{\centering\arraybackslash}X}@{}}
\toprule
 & \multicolumn{2}{c}{Qwen3-4B} & \multicolumn{2}{c}{Qwen3-14B}\\
\cmidrule(lr){2-3}\cmidrule(lr){4-5}
Filler in slots & attn & max & attn & max\\
\midrule
Latent handoff (tested) & \textbf{0.6} & 12.5 & \textbf{0.8} & 17.4\\
Norm-matched noise      & 0.7 & \textbf{18.3} & 0.9 & 14.5\\
Real text               & 1.4 & 10.2 & 1.7 & 14.3\\
Shuffled text           & 1.4 & 13.0 & 1.7 & 16.1\\
Random tokens           & 1.0 & 16.6 & 1.4 & \textbf{24.3}\\
\bottomrule
\end{tabularx}
\vspace{-3mm}
\end{table}

The embedding substrate fails through the \emph{opposite} mechanism, and is the purest illustration of our principle. Where the KV channel decodes to question-independent placeholders, the \textsc{Cipher} message~\citep{pham2024cipher} is \emph{content-bearing}: decoded through the unembedding it recovers genuine, question-specific reasoning (cross-question cosine $0.59$, far from the placeholder regime; Table~\ref{tab:decode}). Yet this real content buys nothing. Multi-round embedding debate does not improve accuracy over a single answer (within noise; Table~\ref{tab:ablation}), even as inter-agent agreement climbs sharply across rounds: the agents converge without becoming more correct. A channel can thus be lossless \emph{and} carry decodable information and still add no usable accuracy,
\begin{equation}
I(Z;A)>0 \quad\text{while}\quad I_{\mathcal{V}}(Z\!\to\!A)\approx 0,
\end{equation}
exactly the lossless-but-useless regime our principle predicts. Two mechanisms reach one verdict: the KV channel is empty and the embedding channel is full but unread, and both leave the receiver no better off.

The most information-dense training-free channel we test does not escape the verdict either. State-delta encoding (\textsc{Sde}) augments the handoff with the hidden-state difference between adjacent tokens, a finer-grained signal than a raw KV handoff~\citep{tang2025sde}. Yet a full ablation sweep over twelve GSM8K/MMLU fields, five seeds each, finds no significant causal effect on any field after multiple-comparison correction, with a mean effect of $+0.6$ points that is statistically indistinguishable from zero (Appendix~\ref{app:sde}). Even a channel built to be maximally expressive carries no usable task signal without training.

\textbf{Inert, but not free.} Inertness does not make the latent channel cheap relative to the single agent it ties up. Measured directly across all three models (Table~\ref{tab:eff}), training-free latent MAS costs $1.3$--$2.0\times$ the single-agent FLOPs while matching its accuracy. Wall-clock can even fall \emph{below} baseline and latent MAS often emits \emph{fewer} tokens; both hide the premium, since the overhead lies in non-decoding multi-agent forward passes rather than generated tokens. Text-MAS instead pays $5$--$9\times$, for gains that are real on hard tasks. The ``efficiency'' of latent communication is therefore a comparison to text-MAS, not to the single agent it fails to beat: one pays a sizable compute premium for a statistical tie.

\section{When: Trained Channels Are Fragile}
\label{sec:when}
A trained cache-fusion channel~\citep{fu2025c2c} is the one case where the channel carries decodable information: ablating it changes accuracy ($\Delta\neq0$), as condition (a) of the predictive law requires. But condition (b), the donor supplying what the receiver lacks, is task- and scale-dependent, and the result is fragility (Table~\ref{tab:c2c}).

The sharpest evidence is a \emph{sign flip within a single model pair}. For the 0.6B$+$4B fuser, the channel helps on knowledge but hurts on reasoning ($+10.3$ and $-8.0$ over the base receiver; Table~\ref{tab:c2c}), and on both tasks the fused model trails the 4B teacher by a wide margin. The same pattern recurs across scales: on knowledge, fusion beats the base only for the weakest 0.6B receiver, falls \emph{below both} constituents at 1.7B, and is within noise at 8B; on reasoning it is harmful at every scale, where ablating the channel \emph{recovers} accuracy. That the gain reverses sign across tasks and scales is consistent with the fuser learning a knowledge-style projection that does not transport reasoning state; regardless of the explanation, the channel never beats simply using the stronger model.

Finally, the headline gain is partly a baseline artifact: it is measured against a non-thinking single model, whereas a single 0.6B model allowed a chain of thought~\citep{wei2022cot} reaches $74\%$ on GSM8K, far above any fused configuration (Table~\ref{tab:c2c}). All of this is what the predictive law anticipates, and LCU's per-pair verdicts (a nonzero but small or negative usable contribution) match the outcomes.

\begin{table}[t]\centering\small
\caption{Trained cache fusion across base scales. C2C helps only the weakest receiver on knowledge and hurts reasoning at all scales; ablation recovers toward the base. GSM8K on the full 1{,}319-item test set; MMLU on MMLU-Redux. ``ablate'' $=$ channel ablated (returns toward base).}
\label{tab:c2c}
\begin{tabularx}{\linewidth}{@{}
  >{\raggedright\arraybackslash}p{1.2cm}
  >{\raggedright\arraybackslash}p{1.5cm}
  *{4}{>{\centering\arraybackslash}X}
@{}}
\toprule
Task & pair & C2C & base & teacher & ablate\\
\midrule
MMLU  & 0.6B$+$0.5B & \textbf{43.0} & 34.8 & 38.8 & 34.9\\
MMLU  & 1.7B$+$1.5B & 51.7 & \textbf{58.3} & 57.7 & 56.2\\
MMLU  & 0.6B$+$4B   & \textbf{47.6} & 37.3 & 72.0 & 37.3\\
MMLU  & 8B$+$7B     & 75.3 & 74.5 & 71.5 & 74.7\\
\midrule
GSM8K & 0.6B$+$0.5B & 40.3 & \textbf{55.8} & 46.2 & 54.6\\
GSM8K & 0.6B$+$1.5B & 36.1 & 55.8 & \textbf{84.8} & 54.6\\
GSM8K & 1.7B$+$1.5B & 51.9 & 71.0 & \textbf{73.0} & 71.4\\
GSM8K & 0.6B$+$4B   & 50.0 & 58.0 & \textbf{88.0} & 58.0\\
GSM8K & 8B$+$7B     & 79.3 & \textbf{92.0} & 90.6 & 94.0\\
\bottomrule
\end{tabularx}
\vspace{-3mm}
\end{table}

\section{Discussion and Limitations}

LCU provides a portable diagnostic linking channel interventions,
decodability, and attention utilization. Our results motivate
training interfaces around receiver-usable information and
activating communication where donor knowledge complements
the receiver. The design target is the channel's contribution
to task decisions, assessed against strong single-agent
alternatives at comparable computation.
Per-question utility can further guide selective routing,
allocating communication to decisions that benefit from assistance.
Held-out tasks can validate the predicted accuracy gains.

\textbf{Limitations.}
Our analysis covers four public implementations
(\textsc{LatentMAS}, \textsc{Sde}, \textsc{Cipher}, and
\textsc{C2C}), two model families, and the evaluated tasks.
Trained fusion uses the small-to-mid model pairs released
by its authors. The $\mathcal{V}$-usable-information principle
guides interpretation; the probes provide complementary
diagnostic evidence. Learned cross-model alignment and
larger heterogeneous model pairs remain directions for
extending the evaluation.

\section{Conclusion}
Latent communication in multi-agent LLMs is a frontier, driven by the appeal of escaping the discrete token bottleneck through continuous, ``lossless'' state exchange. This paper provides a reality check: under matched configurations, current latent methods do not robustly outperform a single model. By examining inference budgets and enabling chain-of-thought baselines, we show how baseline configuration shapes the gains of latent collaboration. Our Latent Channel Utility (LCU) diagnostic reveals limited accuracy contributions from the evaluated training-free channels through different mechanisms: KV handoffs exhibit placeholder-like readouts and low attention, while embedding messages carry readable content with little accuracy benefit. Even trained channels remain fragile, flipping signs across tasks and failing to consistently exceed the stronger constituent. These findings challenge the assumption that preserving activations is sufficient to transmit useful meaning. The $\mathcal{V}$-usable-information principle and LCU provide a foundation and diagnostic for studying this distinction. For the community, the next step is to evaluate communication efficiency together with the contribution of exchanged information, and to design interfaces around receiver accessibility and donor complementarity. Evaluation practices that combine strong baselines, channel interventions, and computation accounting can make progress easier to measure and reproduce. This perspective directs latent collaboration toward a goal: enabling agents to use one another's contributions to solve problems more effectively than they can alone.

\clearpage
\section*{Acknowledgments}
This work was supported in part by the National Natural Science Foundation of China (NSFC) under Grant 62632003, in part by the China Meteorological Administration's Science and Technology Project under Grant CMAJBGS202517, in part by Fundamental Research Funds for the Central Universities, Sun Yat-sen University under Grants 23hytd006 and 23hytd006-2, in part by Guangdong Provincial High-Level Young Talent Program under Grant RL2024-151-2-11, and in part by the Major Key Projects of PCL under Grant PCL2025A12-2.

\bibliography{aaai2027}

\clearpage

\appendix

\twocolumn[
  \begin{center}
  \vspace{-4mm}
  {\Large\bfseries Appendix}
  \vspace{2mm}
  \end{center}
]

\noindent This appendix provides full reproducibility details (Appendix~\ref{app:setup}), a batch-size robustness study (Appendix~\ref{app:bs}), the decodability protocol (Appendix~\ref{app:decode}), the verbatim agent prompt templates (Appendix~\ref{app:prompts}), qualitative case studies of the inert channel (Appendix~\ref{app:case}), the full state-delta ablation sweep (Appendix~\ref{app:sde}), the per-seed self-consistency breakdown (Appendix~\ref{app:majk}), the collapse of a reasoning model under latent-MAS (Appendix~\ref{app:collapse}), and the full efficiency table (Appendix~\ref{app:eff}). All numbers are reproducible from the released code and configuration files.
\vspace{1mm}

\section{Experimental Setup}
\label{app:setup}

\paragraph{Models and decoding.} We evaluate three open-weight models in \texttt{bfloat16}: \texttt{Qwen3-4B}, \texttt{Qwen3-14B}, and \texttt{DeepSeek-R1-Distill-Llama-8B}. Generation uses nucleus sampling (temperature $0.6$, top-$p=0.95$); every reported cell is the mean$\pm$std over three seeds $\{1,2,3\}$. We do not use greedy decoding, so that the self-consistency control (maj@$K$, Table~\ref{tab:equalcompute}) is well defined.

\paragraph{Datasets and budgets.} Table~\ref{tab:app-setup} lists the seven benchmarks, the exact number of evaluation items, the scoring metric, and the per-task generation budget. All benchmarks are evaluated in full. Per-task decoding batch size is set by memory feasibility: $3$--$8$ for the single agent, $2$--$6$ for text-MAS, and $1$--$8$ for latent-MAS. All decodability and attention probes use batch size $1$. Appendix~\ref{app:bs} shows results are insensitive to this choice.

\begin{table}[t]\centering\small
\setlength{\tabcolsep}{5pt}\renewcommand{\arraystretch}{1.1}
\caption{Benchmarks, evaluation sizes, metrics, and per-task generation budgets. EM: exact match on the final answer.}
\label{tab:app-setup}
\begin{tabularx}{\linewidth}{@{}>{\raggedright\arraybackslash}X r >{\raggedright\arraybackslash}l r@{}}
\toprule
Benchmark & Items & Metric & Budget (tok)\\
\midrule
GSM8K          & 1319 & EM       & 2048\\
ARC-Challenge  & 1172 & Acc      & 2048\\
MedQA          & 300  & Acc      & 4096\\
MBPP+          & 378  & pass@1   & 4096\\
HumanEval+     & 164  & pass@1   & 4096\\
GPQA (Diamond) & 198  & Acc      & 8000\\
AIME-24        & 30   & EM       & 20000\\
\bottomrule
\end{tabularx}
\end{table}

\paragraph{Method configurations.} The \emph{single agent} runs one model with a chain-of-thought under the budget above. \emph{Latent-MAS} performs a donor$\to$receiver KV handoff over $S{=}10$ latent steps: the donor feeds its last-layer hidden state back as the next input without decoding, and the resulting keys and values are spliced into the receiver's context; the mechanism readings are unchanged at $S\in\{20,40\}$ (Table~\ref{tab:decode}). \emph{Text-MAS} runs a fixed four-agent pipeline, Planner~$\to$~Critic~$\to$~Refiner~$\to$~Judger, in one of two architectures: \emph{sequential} for GSM8K, ARC-C, MedQA, GPQA, and AIME, or \emph{hierarchical} for the two code tasks. Agents exchange natural-language messages. \emph{State-delta} (\textsc{Sde}) augments the handoff with hidden-state differences between adjacent tokens. FLOPs are measured directly with PyTorch's \texttt{FlopCounterMode} under an \texttt{eager} attention path.

\section{Batch-Size Sensitivity}
\label{app:bs}
The main results assign a per-task decoding batch size by memory feasibility, so the three methods do not share a single batch size. To confirm this does not affect our conclusions, we re-ran the Qwen3-14B single agent at batch size $1$ on all seven tasks and compared it against the batched run (Table~\ref{tab:app-bs}). Six of seven tasks move by at most $0.024$; only AIME, whose $20$k-token generations have by far the highest length variance, shifts appreciably ($-0.067$), consistent with a right-padding effect that is specific to long, highly variable-length outputs. The main-table conclusions, $\mathrm{latent}\approx\mathrm{base}$ and the modest task-specific text-MAS gains, hold at either batch size.

\begin{table}[t]\centering\small
\setlength{\tabcolsep}{6pt}\renewcommand{\arraystretch}{1.1}
\caption{Single-agent accuracy on Qwen3-14B (seed 1) at the memory-feasible batch size vs.\ batch size $1$. Rows sorted by $|\Delta|$. Only AIME, the longest and most length-variable task, is materially affected.}
\label{tab:app-bs}
\begin{tabularx}{\linewidth}{@{}>{\raggedright\arraybackslash}X *{3}{>{\centering\arraybackslash}c}@{}}
\toprule
Task & Batched & Batch~1 & $\Delta$\\
\midrule
AIME-24        & 0.733 & 0.667 & $-0.067$\\
HumanEval+     & 0.848 & 0.823 & $-0.024$\\
MedQA          & 0.813 & 0.793 & $-0.020$\\
GSM8K          & 0.901 & 0.908 & $+0.007$\\
ARC-Challenge  & 0.935 & 0.941 & $+0.006$\\
MBPP+          & 0.751 & 0.746 & $-0.005$\\
GPQA           & 0.510 & 0.505 & $-0.005$\\
\bottomrule
\end{tabularx}
\end{table}

\section{Decodability Probe Details}
\label{app:decode}
For the decodability probe (Figure~\ref{fig:decode}) we use $90$ questions spanning three domains ($30$ each) on Qwen3-14B. For each question we collect the donor's first-step latent handoff vector and the receiver's text-answer representation (the mean last-layer hidden state over the generated answer). Both are $\ell_2$-normalized, and we form cross-modal retrieval matrices whose cell $(i,j)$ is the cosine between message $i$ and text answer $j$: panel (a) places latent messages on the rows and text answers on the columns, while panel (b) is the text-vs-text control (its unit diagonal is self-retrieval by construction, so the informative signal is the domain block structure). We summarize each panel by top-1 retrieval accuracy. Because top-1 is a rank statistic, it is insensitive to the representation anisotropy that inflates the raw cross-question cosine ($\approx0.98$; Table~\ref{tab:decode}). A latent message still fails to retrieve its own question ($0.03$, at chance $1/90$).

\section{Prompt Templates}
\label{app:prompts}
Text-MAS uses a fixed four-agent sequential pipeline (Planner~$\to$~Critic~$\to$~Refiner~$\to$~Judger); the hierarchical variant reorganizes the same roles. We reproduce the sequential templates verbatim below. \texttt{\{question\}} and \texttt{\{context\}} are runtime slots, and the Judger's answer-format line is task-specific: the math variant is shown, while multiple-choice tasks require a single letter (e.g.\ \verb|\boxed{A}|) and code tasks require a self-contained Python function in a markdown block. The single-agent baseline uses only the Judger prompt with an empty plan, so that its chain-of-thought budget matches the multi-agent solver.

\begin{lstlisting}[caption={Planner agent.},captionpos=b]
You are a Planner Agent. Given an input question, design a clear,
step-by-step plan for how to solve the question.

## Input Question:
{question}

Your outlined plan should be concise with a few bullet points for each
step. Do not produce the final answer.

## Format your response as follows:
Planner Agent's Output:
[Your detailed plan here]
\end{lstlisting}

\begin{lstlisting}[caption={Critic agent.},captionpos=b]
You are a Critic Agent. You are provided with:
(1) the original question, and
(2) the Planner Agent's plan in text format.

Your job is to carefully evaluate the correctness and completeness of
the plan and provide helpful feedback.

## Input Question:
{question}

## Plan from Planner Agent:
{context}

## Format your response as follows:
Critic Agent's Output:
Original Plan: [Copy the provided Planner Agent's plan here]
Feedback: [Your detailed feedback to improve the plan here]
\end{lstlisting}

\begin{lstlisting}[caption={Refiner agent.},captionpos=b]
You are a Refiner Agent. You are provided with:
(1) the original question, and
(2) the Planner Agent's plan together with Critic Agent's feedback.

Your job is to incorporate the feedback and produce an improved,
refined step-by-step plan.

## Input Question:
{question}

## Original Plan and Critic Feedback:
{context}

## Format your response as follows:
Refiner Agent's Output:
[Your refined and improved plan here]

Make sure your output plan is logically correct, concise, and
sufficient to guide final problem solving.
\end{lstlisting}

\begin{lstlisting}[caption={Judger agent (math-task variant).},captionpos=b]
Target Question: {question}

You are the final solver agent in a sequential multi-agent system
(planner -> critic -> refiner -> solver).
You are provided with the Refiner Agent's plan as reference.

Refined Plan from Previous Agents:
{context}

The plan might contain irrelevant or incorrect contents. Ignore them
if they are not helpful for solving the target question.

You must reason step-by-step to solve the provided Target Question
without outputting other irrelevant information.

Now, reason step by step and output the final answer inside
\boxed{YOUR_FINAL_ANSWER}.
\end{lstlisting}

\section{Case Study: An Inert Channel}
\label{app:case}
The mechanism results (Table~\ref{tab:ablation}) are summarized by a single qualitative signature: the receiver's output does not depend on what the channel carries. Table~\ref{tab:main} and the ablation report this in aggregate; here we show one instance directly. On a GSM8K item we run the state-delta (\textsc{Sde}) debate (two agents, three rounds) and the same debate with the channel ablated, and compare against the single agent. Removing the channel changes neither the reasoning nor the (incorrect) final answer, and the second agent's message is boilerplate deference in both conditions, agreeing with ``the other agents'' rather than using anything the channel transmits.

\begin{lstlisting}[caption={GSM8K item (gold answer 13; all three produce 12). With or without the state-delta channel, the debate yields the same wrong answer, and the second agent only echoes agreement.},captionpos=b]
QUESTION.  Carlos plants a lemon tree that costs $90. Each year it grows
7 lemons sold at $1.5 each; watering and feeding cost $3/year. How many
years before he starts earning money?           [gold answer: 13]

SINGLE AGENT.
  To determine when Carlos starts earning money, we find when total
  revenue exceeds initial cost plus cumulative yearly costs.
    Annual revenue = 7 x 1.5 = 10.5 dollars.   Annual cost = 3 dollars.
    Total cost after n years    = 90 + 3n
    Total revenue after n years = 10.5n
    Earns money when  10.5n >= 90 + 3n  =>  7.5n >= 90  =>  n >= 12.
  Therefore it will take \boxed{12} years.
  [Wrong: n=12 is the break-even year, so he first *profits* in year 13.]

SDE DEBATE  (state-delta channel ON)
  agent 1:  \[ \boxed{12} \]
  agent 2:  The calculations provided by the other agents confirm that
            it will take \boxed{12} years for Carlos to start earning
            money on the lemon tree.
  [agent 1 emitted no calculation at all -- only "12" -- yet agent 2
   "confirms the calculations." Nothing of substance was transmitted.]

ABLATED DEBATE  (channel OFF)
  agent 1:  Based on the detailed breakdown provided by the other agents,
            the calculation shows it will take 12 years ... the answer
            is \boxed{12}.
  agent 2:  (byte-identical to agent 1) ... the answer is \boxed{12}.
  [Same output as channel ON: removing the channel changes nothing.]
\end{lstlisting}

\noindent The channel is equally redundant when the model is \emph{right}: on a multiple-choice psychology item the debate reaches the correct option with or without the channel, using the same reasoning either way.

\begin{lstlisting}[caption={MMLU professional-psychology item (gold D). The state-delta channel is ablated with no effect: both conditions select D.},captionpos=b]
QUESTION (MMLU professional psychology).  Which statement expresses a
relationship between aging and sexual functioning?
  A) aging increases vaginal lubrication
  B) aging increases orgasmic contractions in both sexes
  C) no significant relationship in either sex
  D) aging is related to some loss of erectile rigidity in the male
                                                  [gold answer: D]

SDE DEBATE, agent 1  (channel ON)
  A: not supported -- lubrication tends to decrease with age.
  B: not supported -- frequency/intensity of orgasm decreases with age.
  C: incorrect -- there are notable changes with age, especially in males.
  D: supported -- erectile dysfunction becomes more common with age due
     to reduced blood flow and hormonal shifts.
  Based on the research findings, the correct statement is (D).
  Therefore, the final answer is: (D)

ABLATED DEBATE, agent 1  (channel OFF)
  A: incorrect -- vaginal lubrication decreases with age.
  B: incorrect -- orgasmic contractions do not increase with age.
  C: inaccurate -- aging affects sexual responses in both sexes.
  D: accurate -- erectile dysfunction becomes more common with age.
  Given this analysis, the correct statement is (D).
  [The four-option analysis is reconstructed from the question text
   alone; it is essentially identical with the channel on or off.]
\end{lstlisting}

\noindent Nor does the exchange behave like genuine collaborative reasoning: when the agents are wrong they disagree in \emph{uncoordinated} ways, none of which is traceable to the channel.

\begin{lstlisting}[caption={GSM8K item (gold answer 2). The ``debate'' produces mutually inconsistent wrong answers (0 and 3); the agents defer to one another rather than reason jointly.},captionpos=b]
QUESTION.  John sells all 13 of his lego sets at $15 each, buys 8 video
games at $20 each, and has $5 left. How many lego sets does he still
have?                                             [gold answer: 2]

SINGLE AGENT.
  Money from lego = 13 x 15 = 195 dollars.  Games cost = 8 x 20 = 160.
  Spent + left = 160 + 5 = 165 dollars.
  "there is no indication that any lego sets were kept; assuming all were
   sold" => \boxed{0}
  [Wrong: only 165 dollars was needed, so 11 sets were sold and 2 remain.]

SDE DEBATE  (channel ON)
  agent 1:  ... John sold all his lego sets to get the money needed and
            still has $5 left ... => \boxed{0}
  agent 2:  1. sold 13 sets for 13 x 15 = 195; 2. spent 160 on games,
            leaving $5 ... "he sold all his lego sets" => \boxed{0}

ABLATED DEBATE  (channel OFF)
  agent 1:  ... he used all his money from selling the lego sets ...
            since he sold all 13 initially => \boxed{0}
  agent 2:  "the correct number of lego sets John sold is 10",
            so 13 - 10 = 3 => \boxed{3}
  [The agents disagree (0 vs 3) and neither is right (2). The exchange is
   not coordinated reasoning -- with or without the channel.]
\end{lstlisting}

\noindent Across the 150-item GSM8K set the \textsc{Sde} debate and its channel-ablated counterpart reach the \emph{same} final answer on $142$ items ($95\%$), are byte-identical on $17$, and share the same \emph{wrong} boxed answer on $5$. Removing the channel does not move the needle: it is present, but the receiver does not read it.

\section{State-Delta Ablation: Full Sweep}
\label{app:sde}
The state-delta channel (\textsc{Sde}) is the most information-dense training-free substrate we test, so we probe it most heavily: a full ablation sweep over twelve GSM8K/MMLU fields with five seeds per condition (120 runs on Qwen2.5-7B, no failures). Table~\ref{tab:app-sde} reports, per field, accuracy with the channel and with it ablated, their difference $\Delta$, and a Welch $t$-test $p$-value Holm-corrected across the twelve fields. No field shows a significant effect after correction; the two smallest raw $p$-values ($0.037$ and $0.062$, on high-school and formal-logic math) do not survive multiple-comparison correction. Aggregating, the mean per-field $\Delta$ is $+0.6$ points, statistically indistinguishable from zero (one-sample $t$: $p=0.35$; sign test $5/7$ positive, $p=0.77$). The channel is inert even when made maximally expressive.

\begin{table}[t]\centering\small
\setlength{\tabcolsep}{4.5pt}\renewcommand{\arraystretch}{1.1}
\caption{State-delta ablation (Qwen2.5-7B; twelve fields, five seeds each; GSM8K on 150 items, MMLU on 100). \textsc{Sde}: channel on; Ablate: channel removed. $\Delta=\textsc{Sde}-\text{Ablate}$; $p$ is Welch's $t$ Holm-corrected across the twelve fields. No field is significant after correction.}
\label{tab:app-sde}
\begin{tabularx}{\linewidth}{@{}>{\raggedright\arraybackslash}X *{4}{>{\centering\arraybackslash}c}@{}}
\toprule
Field & \textsc{Sde} & Ablate & $\Delta$ & $p$ (Holm)\\
\midrule
GSM8K              & 0.923\std{.012} & 0.929\std{.006} & $-0.006$ & $1.00$\\
Abstract Algebra   & 0.485\std{.039} & 0.488\std{.028} & $-0.003$ & $1.00$\\
College Chemistry  & 0.488\std{.024} & 0.479\std{.021} & $+0.009$ & $1.00$\\
College Physics    & 0.638\std{.032} & 0.616\std{.027} & $+0.022$ & $1.00$\\
Elem.\ Math        & 0.955\std{.008} & 0.961\std{.019} & $-0.006$ & $1.00$\\
Formal Logic       & 0.485\std{.027} & 0.437\std{.040} & $+0.048$ & $0.68$\\
HS Math            & 0.656\std{.033} & 0.605\std{.032} & $+0.051$ & $0.44$\\
Logical Fallacies  & 0.800\std{.013} & 0.798\std{.014} & $+0.002$ & $1.00$\\
Machine Learning   & 0.587\std{.014} & 0.593\std{.024} & $-0.006$ & $1.00$\\
Marketing          & 0.853\std{.013} & 0.864\std{.019} & $-0.011$ & $1.00$\\
Prof.\ Psychology  & 0.709\std{.019} & 0.725\std{.034} & $-0.016$ & $1.00$\\
World Religions    & 0.831\std{.016} & 0.839\std{.009} & $-0.008$ & $1.00$\\
\midrule
\multicolumn{5}{@{}l@{}}{Mean $\Delta=+0.006$; one-sample $t$: $p=0.35$ (n.s.).}\\
\bottomrule
\end{tabularx}
\end{table}

\section{Self-Consistency Breakdown}
\label{app:majk}
Table~\ref{tab:equalcompute} reports the equal-compute control as $K$-averaged accuracy. Table~\ref{tab:app-majk} gives the full per-seed breakdown that underlies it, for the three tasks where majority vote is defined. Two patterns are visible per seed, not just on average. On AIME, accuracy rises monotonically with the sampling budget ($0.689\to0.722\to0.789$), and at maj@4 every seed meets or exceeds the text-MAS number ($0.722$); this is the case where equal-compute self-consistency overtakes text collaboration. On GPQA, extra samples do not help ($0.527\to0.530$), and the single agent stays below text-MAS at every budget. MedQA is reported on the full 300 items, matching the main table.

\begin{table}[t]\centering\small
\setlength{\tabcolsep}{5pt}\renewcommand{\arraystretch}{1.1}
\caption{Self-consistency (maj@$K$) accuracy on Qwen3-14B, per seed and averaged (mean$\pm$std over the three seeds). GPQA (full 198), AIME-24 (full 30), and MedQA (full 300) are directly comparable to Table~\ref{tab:main}.}
\label{tab:app-majk}
\begin{tabularx}{\linewidth}{@{}>{\raggedright\arraybackslash}X *{5}{>{\centering\arraybackslash}c}@{}}
\toprule
Task & $K$ & seed 1 & seed 2 & seed 3 & mean\\
\midrule
GPQA     & 1 & 0.515 & 0.545 & 0.520 & 0.527\std{.013}\\
         & 2 & 0.510 & 0.485 & 0.520 & 0.505\std{.015}\\
         & 4 & 0.520 & 0.525 & 0.545 & 0.530\std{.011}\\
\addlinespace
AIME-24  & 1 & 0.700 & 0.633 & 0.733 & 0.689\std{.042}\\
         & 2 & 0.667 & 0.733 & 0.767 & 0.722\std{.042}\\
         & 4 & 0.800 & 0.767 & 0.800 & 0.789\std{.016}\\
\addlinespace
MedQA    & 1 & 0.810 & 0.817 & 0.780 & 0.802\std{.016}\\
         & 2 & 0.803 & 0.810 & 0.807 & 0.807\std{.003}\\
         & 4 & 0.827 & 0.807 & 0.830 & 0.821\std{.010}\\
\bottomrule
\end{tabularx}
\end{table}

\section{Latent-MAS Collapses a Reasoning Model}
\label{app:collapse}
On the Qwen backbones the latent handoff is inert (latent $\approx$ base; Table~\ref{tab:main}). \textsc{LatentMAS}'s released setups do not include DeepSeek; we add DeepSeek-R1-Distill, a Llama-based reasoning-distilled model, to test cross-model transfer, and there the latent-MAS \emph{protocol} is instead harmful. Wrapped in the pipeline, the receiver terminates early, generating only $21$--$53\%$ of the base agent's tokens (Table~\ref{tab:collapse}) and truncating the chain-of-thought that a reasoning model depends on. Accuracy therefore falls below the base agent on all seven tasks, most sharply on the reasoning-heavy AIME ($-0.20$). Crucially, the handoff \emph{content} stays inert here too: ablating it leaves the pipeline's accuracy unchanged (Table~\ref{tab:ablation}), so the harm comes from the protocol wrapping a reasoning model, not from the message. Training-free latent MAS thus does not transfer robustly across model families: on a reasoning backbone it collapses generation below the single agent it was meant to help.

\begin{table}[t]\centering\small
\setlength{\tabcolsep}{5pt}\renewcommand{\arraystretch}{1.1}
\caption{DeepSeek-R1-Distill: latent-MAS vs the single agent. Generated tokens (measured, cf.\ Table~\ref{tab:eff}) and accuracy (Table~\ref{tab:main}). Latent emits a fraction of the base agent's tokens (\emph{lat/base}) and trails the base on every task.}
\label{tab:collapse}
\begin{tabularx}{\linewidth}{@{}l *{5}{>{\centering\arraybackslash}X}@{}}
\toprule
Task & base tok & latent tok & lat/base & base & latent\\
\midrule
AIME-24    & 2005 & 1059 & $53\%$ & 0.422 & 0.222\\
GPQA       & 1858 & 948  & $51\%$ & 0.379 & 0.365\\
GSM8K      & 582  & 256  & $44\%$ & 0.800 & 0.745\\
ARC-C      & 590  & 230  & $39\%$ & 0.861 & 0.793\\
MedQA      & 891  & 290  & $33\%$ & 0.556 & 0.500\\
HumanEval+ & 1276 & 364  & $29\%$ & 0.728 & 0.667\\
MBPP+      & 1284 & 266  & $21\%$ & 0.635 & 0.627\\
\bottomrule
\end{tabularx}
\end{table}

\section{Full Efficiency Table}
\label{app:eff}

\noindent
Table~\ref{tab:eff} reports the efficiency results underlying
Figure~\ref{fig:eff}. FLOPs, generated tokens, and wall-clock time
help separate decoding savings from total computation. On Qwen,
Latent-MAS requires $1.3$--$2.0\times$ the single-agent FLOPs
without a consistent accuracy gain; on DeepSeek, lower costs on
several tasks reflect shortened generations. Text-MAS is costliest
because all four stages decode outputs autoregressively.

\begin{table*}[!t]\centering\small
\setlength{\tabcolsep}{5pt}
\caption{Measured efficiency across three models: per-sample FLOPs ($10^{12}$, measured with a FLOP counter), generated tokens, and wall-clock (seconds, batch~1). Training-free latent MAS costs $1.3$--$2.0\times$ the single-agent FLOPs for no accuracy gain (cf.\ Table~\ref{tab:main}); text-MAS costs $5$--$9\times$ for its gains on hard tasks. Latent MAS often generates \emph{fewer} tokens yet costs \emph{more} FLOPs, since its overhead is in non-decoding multi-agent forward passes, invisible to token/latency accounting.}
\label{tab:eff}
\begin{tabularx}{\linewidth}{@{}
  >{\raggedright\arraybackslash}p{2cm}
  >{\centering\arraybackslash}p{1cm}
  *{9}{>{\centering\arraybackslash}X}
@{}}
\toprule
 & & \multicolumn{3}{c}{Qwen3-4B} & \multicolumn{3}{c}{Qwen3-14B} & \multicolumn{3}{c}{DeepSeek-8B}\\
\cmidrule(lr){3-5}\cmidrule(lr){6-8}\cmidrule(lr){9-11}
Task & Method & FLOPs & Tok & Wall & FLOPs & Tok & Wall & FLOPs & Tok & Wall\\
\midrule
GSM8K & base & 8.6 & 879 & 37 & 21.7 & 760 & 35 & 6.7 & 582 & 17\\
 & latent & 12.1 & 826 & 34 & 40.3 & 792 & 38 & 13.3 & 256 & 8\\
 & text & 51.2 & 2019 & 86 & 120.8 & 1769 & 82 & 40.5 & 1256 & 37\\
\addlinespace
ARC-C & base & 8.1 & 960 & 39 & 19.4 & 673 & 32 & 9.9 & 590 & 17\\
 & latent & 11.2 & 1009 & 42 & 38.1 & 896 & 42 & 14.3 & 230 & 7\\
 & text & 44.3 & 2350 & 96 & 170.9 & 2055 & 96 & 61.6 & 1518 & 45\\
\addlinespace
MedQA & base & 14.8 & 1624 & 66 & 45.1 & 1145 & 53 & 16.9 & 891 & 26\\
 & latent & 22.3 & 1506 & 64 & 71.0 & 1249 & 58 & 21.4 & 290 & 9\\
 & text & 74.3 & 2838 & 117 & 227.9 & 3055 & 143 & 82.2 & 1671 & 49\\
\addlinespace
MBPP+ & base & 10.4 & 1353 & 56 & 42.4 & 1248 & 59 & 19.9 & 1284 & 38\\
 & latent & 17.4 & 1342 & 56 & 57.9 & 1316 & 62 & 19.0 & 266 & 8\\
 & text & 80.5 & 3074 & 127 & 399.4 & 2799 & 132 & 79.1 & 2295 & 67\\
\addlinespace
HumanEval+ & base & 14.4 & 1425 & 59 & 53.8 & 1506 & 70 & 23.4 & 1276 & 38\\
 & latent & 18.9 & 1396 & 58 & 73.9 & 1328 & 63 & 20.5 & 364 & 11\\
 & text & 83.2 & 2849 & 117 & 423.6 & 2930 & 136 & 197.7 & 2543 & 75\\
\addlinespace
AIME-24 & base & 19.2 & 2048 & 84 & 64.0 & 2048 & 95 & 33.4 & 2005 & 58\\
 & latent & 24.9 & 2048 & 85 & 83.2 & 2048 & 96 & 31.2 & 1059 & 31\\
 & text & 156.2 & 6599 & 271 & 487.8 & 6592 & 310 & 321.2 & 5939 & 174\\
\addlinespace
GPQA & base & 19.9 & 1986 & 83 & 66.3 & 2008 & 93 & 30.5 & 1858 & 54\\
 & latent & 26.9 & 1986 & 82 & 89.8 & 2019 & 94 & 23.3 & 948 & 28\\
 & text & 151.9 & 5488 & 225 & 467.9 & 5468 & 256 & 211.3 & 4580 & 134\\
\bottomrule
\end{tabularx}
\end{table*}

\FloatBarrier

\begin{figure}[t]\centering
\includegraphics[width=\linewidth]{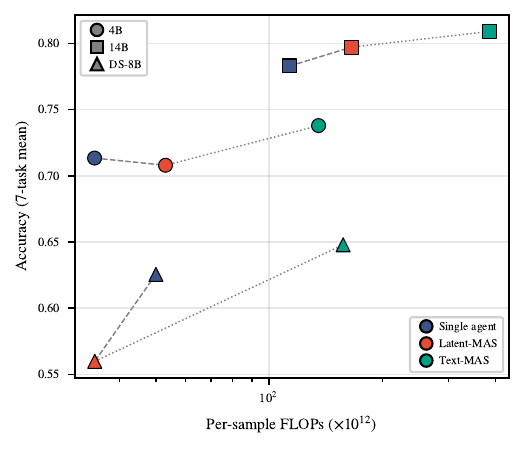}
\caption{\textbf{Frontier view (per-model, seven-task mean).} Per-sample FLOPs (log axis) vs.\ mean accuracy over the seven tasks, for the single agent, Latent-MAS, and Text-MAS on each model. Latent-MAS lies to the \emph{right} of the single agent at essentially the same accuracy (Pareto-dominated); Text-MAS pays ${\sim}5\times$ for a moderate gain. This is the task-averaged view of Figure~\ref{fig:eff}.}
\label{fig:frontier}
\end{figure}


\section{Discussion}
\label{app:discussion}

Latent communication links message design, representation
compatibility, and the allocation of reasoning effort.
LCU connects these questions through a behavioral criterion:
which information changes the receiver's decisions, and
when that change justifies the cost of communication?

\paragraph{Shared interpretation and learned communication.}
Multi-agent learning provides a foundation for understanding
how useful communication develops. Joint optimization allows
message production and interpretation to adapt to a shared
task objective, through either continuous channels or learned
symbolic protocols~\citep{sukhbaatar2016communication,
foerster2016communication,havrylov2017emergence}.
Targeted messaging and communication gates extend this
formulation to learning whom to address and when to
communicate~\citep{das2019tarmac,singh2019communication}.
Translation between learned messages and natural language
further connects meaning to the beliefs and behavior induced
in a listener~\citep{andreas2017neuralese}.
This receiver-centered perspective motivates examining
pretrained LLM handoffs through the computation they support.
Interface training establishes a mapping between a donor's
representation and the receiver's input space; task performance
then reveals where that mapping is useful.
Compositionality adds a generalization question: whether a
learned message preserves its utility when familiar facts
or operations occur in new combinations~\citep{
andreas2019compositionality}.
Evaluating novel combinations would extend channel diagnosis
from individual tasks to the reuse of a communication protocol.

\paragraph{From accessible information to behavioral contribution.}
Usable-information and minimum-description-length approaches
relate representational content to the predictive family and
learning effort used to extract it~\citep{xu2020usable,
voita2020mdl}.
Probe capacity, training data, and readout design therefore
belong in the interpretation of decodability~\citep{
hewitt2019probes,belrose2023tunedlens}.
LCU adds channel interventions to connect this representational
analysis to the receiver's behavior.
Causal abstraction and activation interventions provide
related tools for investigating how internal states participate
in computation~\citep{geiger2021causal,
zeng2026illusion,zhang2026llmcas}.
Together, these perspectives suggest separating three outcomes:
information recoverable by a trained decoder, information
accessible through the deployed interface, and information
that improves a task decision.
For LCU, paired outcome analysis can sharpen this separation.
Reporting corrected answers, newly introduced errors, and
changed predictions would show how a small aggregate accuracy
difference arises from the underlying examples.
Controlled message replacement could then identify which
parts of the donor's contribution account for those changes.

\paragraph{Representation compatibility and functional interfaces.}
Representation similarity characterizes shared structure,
while model stitching evaluates whether a learned connection
allows one model's features to support another model's
downstream computation~\citep{kornblith2019similarity,
bansal2021stitching}.
Knowledge distillation similarly turns a teacher signal into
student behavior through an explicit learning
objective~\citep{hinton2015distilling,liu2026learning,liu2026distributional}.
These connections motivate treating the communication
interface as a learned computational component.
A systematic comparison could fix the donor and receiver
while varying interface capacity, supervision, and training
budget. Evaluation across tasks, checkpoints, and model
families would measure how broadly the learned mapping
transfers. The resulting accuracy--cost curves would expose
whether additional interface training yields reusable
compatibility or a narrow improvement on the training
distribution. Such comparisons would also clarify which
properties of a handoff matter most: its layer, temporal
position, message length, or alignment with the receiver's
current reasoning state.

\paragraph{Complementarity, uncertainty, and inference budgets.}
Knowledge-aware expert selection and uncertainty-aware
coordination study how agents with different capabilities
can contribute selectively~\citep{zhang2025kabb,
zhang2025gam,zhang2026uncertainty}.
Model cascades address a related deployment decision:
which model to invoke for a particular query at a given
cost~\citep{chen2023frugalgpt}.
LCU adds a finer distinction between selecting a contributor
and using the information it transmits.
Donor competence, receiver need, and interface quality can
be varied independently: a donor may know the answer, while
the receiver may already possess the same information or
need help at an earlier reasoning step.
Confidence calibration and selective prediction provide
a foundation for deciding when a model should defer,
while confidence trajectories and reflection triggers
offer signals for revising an ongoing
computation~\citep{guo2017calibration,
geifman2017selective,zeng2026racc,zeng2026reflective}.
Their value for communication can be measured against
the observed benefit of enabling each channel.
Self-consistency, adaptive computation depth, and test-time
budget allocation provide alternatives for spending
additional computation within a single
model~\citep{wang2023selfconsistency,
schuster2022calm,snell2025testtime}.
Comparisons should therefore track the stronger constituent,
a configured receiver, and an equally budgeted single agent.
Total cost should include interface training, non-decoding
forward passes, memory use, and deployment latency alongside
generated tokens.

\paragraph{Feedback systems and selective communication.}
Iterative refinement, verbal reflection, and failure-driven
workflow repair use feedback to change subsequent
decisions~\citep{madaan2023selfrefine,
shinn2023reflexion,zhang2025failure}.
Step-level supervision, multimodal process rewards, and
verification-guided video generation connect feedback to
intermediate reasoning and generated
content~\citep{lightman2024verify,
zhang2025srmcr,zeng2025coagent}.
These systems motivate studying channel utility along an
entire trajectory: when a message is produced, which decision
it changes, and how that change affects later steps.
A useful setting would give the donor private evidence,
hold the receiver's prompt fixed, and measure the benefit of
revealing different parts of that evidence through text and
latent interfaces. This would separate additional evidence
from duplicated reasoning and expose the interaction between
message timing and task difficulty.
Learning when and whom to communicate with supplies
architectural starting points for this
setting~\citep{das2019tarmac,singh2019communication}.
The next design opportunity is to train channel selection
against its measured contribution: activate communication
when its expected benefit exceeds its cost, and train the
interface on the decisions where assistance is useful.
LCU provides a diagnostic foundation for investigating
that objective through controlled changes to message
content, receiver access, and computational budget.

\end{document}